\documentclass[11pt]{article}
\usepackage[preprint]{acl}
\usepackage{times}
\usepackage{latexsym}
\usepackage[T1]{fontenc}
\usepackage[utf8]{inputenc}
\usepackage{microtype}
\usepackage{amsmath,amssymb}
\usepackage{booktabs}
\usepackage{graphicx}
\usepackage{xcolor}
\usepackage{tikz}
\usetikzlibrary{arrows.meta,positioning,calc}

\DeclareMathOperator{\KL}{KL}
\DeclareMathOperator{\clip}{clip}
\DeclareMathOperator{\Ber}{Ber}

\title{CS-OPD: On-Policy Distillation\\with Calibrated Set Supervision}
\author{%
  Bingxiao Wu\textsuperscript{1}\qquad
  Lei Ye\textsuperscript{1}\qquad
  Tao Wu\textsuperscript{1,2}\qquad
  Jian Li\textsuperscript{1}\\[4pt]
  \normalfont\normalsize\textsuperscript{1}\,College of Intelligence Science and Technology, National University of Defense Technology\\
  \normalfont\normalsize\textsuperscript{2}\,School of Future Technology, National University of Defense Technology%
}
\hypersetup{%
  pdftitle={CS-OPD: On-Policy Distillation with Calibrated Set Supervision},
  pdfauthor={Bingxiao Wu, Lei Ye, Tao Wu, Jian Li}%
}

\begin{document}
\maketitle
\begin{abstract}
Sampled-token negative feedback in on-policy distillation (OPD) suppresses teacher-disfavored actions without specifying which alternatives should receive probability or how much they should receive. We introduce CS-OPD, which reformulates negative feedback as calibrated set supervision for directed probability redistribution. Our diagnostics reveal that uncalibrated mass targets are sensitive to teacher concentration, while adding within-set teacher matching improves conditional fit yet lowers task accuracy. CS-OPD adapts the teacher reference to the student's local score scale, selects under-supported teacher candidates, and matches their collective probability through a Bernoulli objective. The student retains freedom over within-set allocation, while positive feedback continues to reinforce sampled tokens. We establish an information-projection interpretation and derive an exact relationship between the local logit-gradient $L_1$ norm and the residual mass gap. Across two Qwen3 Base students and four mathematical reasoning benchmarks, CS-OPD outperforms Vanilla OPD on every benchmark for both students and achieves the highest four-benchmark average among the compared systems. Without supervised warm-start, absolute average-accuracy gains over Vanilla OPD reach 4.82\% at 1.7B and 14.11\% at 0.6B.
\end{abstract}

\section{Introduction}
\label{sec:intro}

\begin{figure*}[t]
\centering
\includegraphics[width=\textwidth]{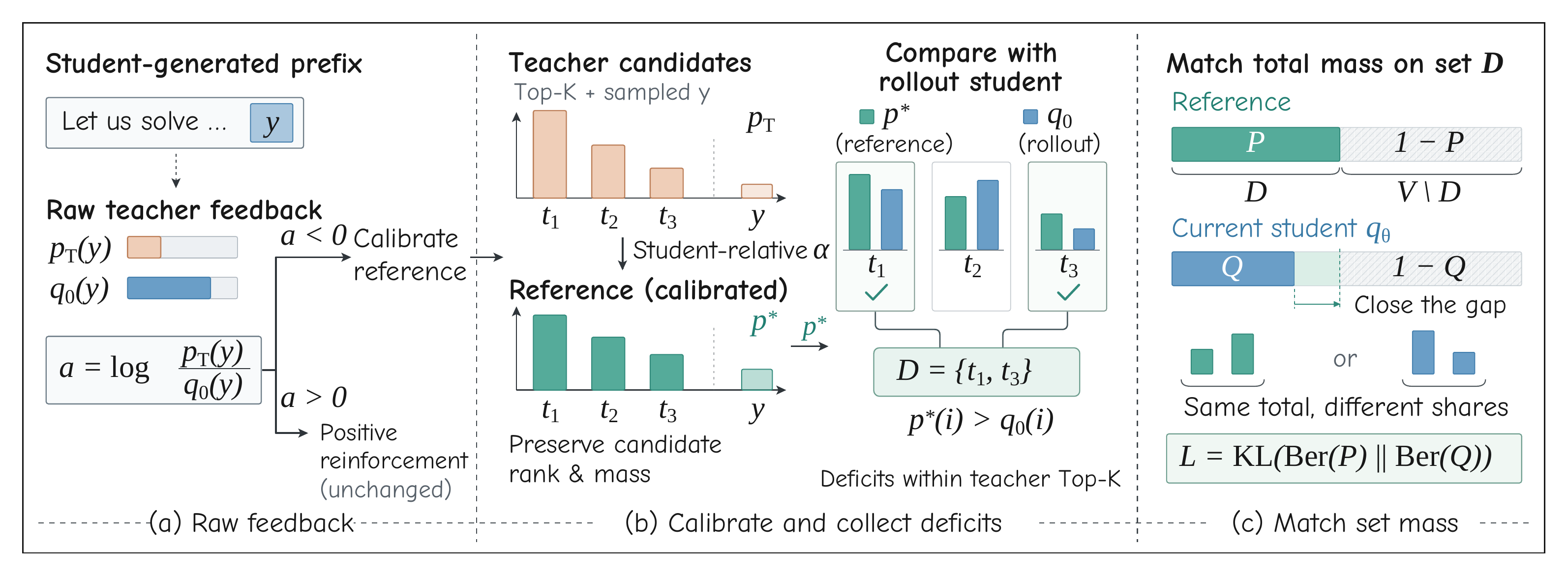}
\caption{\textbf{CS-OPD: calibrated set supervision for negative feedback.}
Calibration adapts the teacher reference to the rollout student while preserving candidate ranking and mass.
Mass supervision matches the deficit set $D$ and its full-vocabulary complement without prescribing internal proportions.
Raw routing and positive reinforcement remain unchanged.
Three teacher top-$K$ candidates plus the sampled token $y$ are shown for illustration; experiments use $K=16$.}
\label{fig:remass-concept}
\end{figure*}

On-policy distillation (OPD) transfers knowledge through teacher feedback on the student's own generations~\citep{minillm,gkd}. It extends probability-based~\citep{kd} and sequence-level~\citep{seqkd} distillation to student-visited states. In sampled-token formulations~\citep{tmlopd}, positive feedback reinforces a generated token, whereas negative feedback suppresses it. Suppression identifies an action to discourage, but leaves the corrective target unspecified: which alternatives should receive more probability, and how much should they receive? This question is especially relevant when training Base students directly from teacher feedback, without supervised warm-start.

Existing methods improve different parts of this process. KAT terminates rollout suffixes exhibiting persistent low-KL agreement while retaining the OPD objective~\citep{kat}. AOPD replaces non-positive sampled feedback with teacher top-$K$ forward-KL guidance~\citep{aopd}. These methods establish the value of selecting informative supervision and providing explicit alternatives. We examine a complementary question: how to construct a corrective target that specifies the required probability mass without requiring the student to reproduce the teacher's allocation among alternatives.

We propose \textbf{CS-OPD}, on-policy distillation with calibrated set supervision (Figure~\ref{fig:remass-concept}). Building on scale-aware distillation~\citep{logitstandardization}, CS-OPD adapts the teacher's local score spread to the rollout student's. At negative-feedback positions, it selects teacher top-$K$ candidates whose calibrated probabilities exceed the student's and uses their collective reference mass as the target. A Bernoulli objective matches this mass against the full-vocabulary complement, allowing alternative allocations within the selected set. Raw feedback continues to determine routing and positive reinforcement.

Our evaluation covers two Qwen3 Base students and four mathematical reasoning benchmarks. CS-OPD improves average sampled correctness over Vanilla OPD on every benchmark for both students and exceeds both Vanilla OPD and AOPD (adapted) in the four-benchmark average (Table~\ref{tab:main}). Controlled diagnostics and training ablations examine the mechanisms behind these gains: changing the negative target improves local answer-likelihood updates, calibration improves reference robustness and task accuracy, and closer conditional teacher fit does not necessarily improve transfer.

Our contributions are:
\begin{itemize}
    \item \textbf{A student-relative target for negative feedback.}
    We construct a calibrated deficit set and supervise its collective probability, providing explicit teacher-directed correction without requiring tokenwise imitation of the teacher head.

    \item \textbf{An analysis of correction geometry and reference robustness.}
    We connect the objective to an information projection, derive an exact relation between its local logit-gradient norm and the remaining mass gap, and identify the conditions under which calibration cancels teacher concentration changes.

    \item \textbf{A diagnostic that distinguishes target quality from update magnitude.}
    Fixed-checkpoint gradient comparisons and equal-norm parameter updates show that set-mass targets provide more useful local answer-likelihood corrections than sampled-token suppression, including clipped suppression (Figure~\ref{fig:negative-signal}).

    \item \textbf{Evidence that finer teacher imitation is not required for effective transfer.}
    Training controls improve conditional teacher fit without improving task accuracy, while CS-OPD achieves the strongest four-benchmark average for both Base students. These findings support calibrated collective correction as an effective alternative to more detailed allocation matching.
\end{itemize}

\section{Examining Negative Feedback}
\label{sec:negative-signal}
\begin{figure*}[t]
\centering
\includegraphics[width=\textwidth]{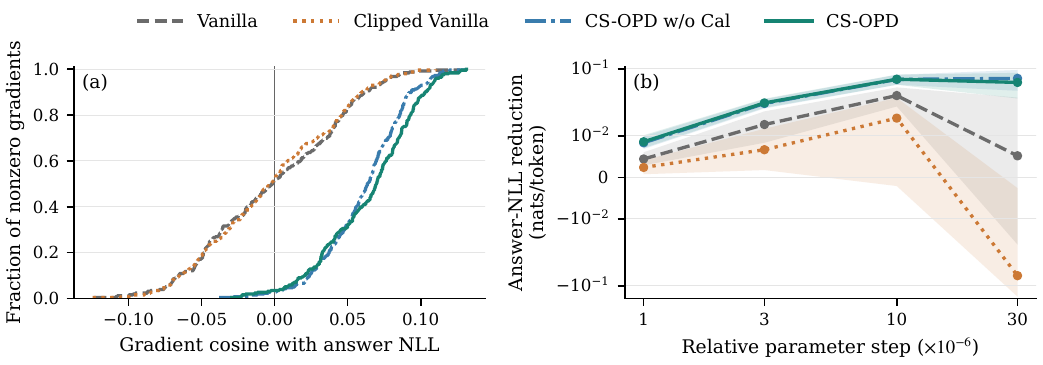}
\caption{Negative-feedback diagnostics on a common bank.
(a) Gradient alignment for 256 signal questions against the mean correct-answer NLL gradient of 512 disjoint probes; the cumulative distribution excludes zero gradients.
(b) Answer-NLL reductions for 16 groups of 16 signals under independent, equal-relative-norm updates
(symmetric-log vertical scale). Shaded 95\% intervals jointly resample signal groups and probes.
All methods use only negative feedback.}
\label{fig:negative-signal}
\end{figure*}

We first test whether negative feedback on a teacher-disfavored sampled token induces a useful local update direction. Starting from the same Qwen3-1.7B-Base checkpoint, we isolate the negative branch of four objectives: Vanilla OPD, Clipped Vanilla, CS-OPD w/o Cal (uncalibrated set-mass supervision), and CS-OPD (calibrated set-mass supervision). Each objective derives its update direction from student rollouts on training questions. We assess this direction using a disjoint set of numeric-answer probes drawn from the same data source, with the mean token-level NLL of the correct answer as the probe objective. Positive feedback is disabled throughout, so the comparison isolates the behavior of the negative objective (Appendix~\ref{app:negative-signal}).

\paragraph{Useful directions beyond reduced gradient magnitude.}
Each negative-objective gradient is assessed by its cosine similarity with the mean correct-answer NLL gradient over the probe set. A positive cosine indicates that descending the negative objective should locally reduce answer NLL. On the common bank of 256 signal questions and 512 disjoint probes, positive alignment is 48.83\% for Vanilla, 48.05\% for Clipped Vanilla, 97.27\% for CS-OPD w/o Cal, and 96.48\% for CS-OPD (Figure~\ref{fig:negative-signal}a).
Starting from the same checkpoint, both mass objectives reduce correct-answer NLL more than Vanilla at all four matched step sizes (Figure~\ref{fig:negative-signal}b). At $s=3\times10^{-6}$, CS-OPD reduces NLL by 0.0246 nats/token and Vanilla by 0.0127, a paired gain of 0.01190 (95\% interval $[0.00737,0.01663]$).
Figure~\ref{fig:negative-margin} compares the same correct answer with a length-matched wrong integer. Under the same updates, the mean change in their log-likelihood margin is near zero or negative for all four methods, with larger decreases at larger steps. A general shift toward numeric tokens could raise the likelihood of both answers. Figure~\ref{fig:negative-signal}b thus establishes a local gain in supplied-answer likelihood. Table~\ref{tab:main} evaluates the correctness of answers generated after training.

\paragraph{A useful mass target still needs a reference scale.}
On a separate bank of initial-student MATH-500 prefixes, we vary teacher concentration while holding
candidate identities, candidate mass, the student and raw routing fixed.
We apply a mass-preserving power transformation with exponent
$\beta\in\{0.5,0.75,1,1.25,1.5,2\}$ and recompute each objective's target.
Each objective is compared with its own $\beta=1$ reference. Changes are averaged equally
across questions in the diagnostic bank (Appendix~\ref{app:event-mechanism}).
Figure~\ref{fig:concentration-current} shows that this changes both the
uncalibrated probability demand and its corrective gradient. Calibration
reduces gradient sensitivity by 97.95\%--99.20\% across the nontrivial perturbations.
The calibrated reference thus sharply reduces variation in the corrective
gradient across teacher concentrations. Together, the diagnostics motivate set-level
correction with a student-relative reference scale, which we evaluate through
the training ablations in Section~\ref{sec:results}.

\section{CS-OPD}
\label{sec:method}

CS-OPD first adapts the teacher reference to the rollout student's local score spread, then identifies a deficit set and matches its total probability (Figure~\ref{fig:remass-concept}). The reference determines which alternatives need support and how much probability they should receive collectively; the loss leaves their internal proportions unspecified.

\subsection{Constructing a calibrated corrective set}

Let $p_T$, $q_0$, and $q_\theta$ denote the frozen teacher, rollout student, and trainable student over vocabulary $V$. At prefix $h=(x,y_{<t})$, the sampled token $y\sim q_0(\cdot\mid h)$ receives raw feedback
\begin{equation}
a=\log p_T(y\mid h)-\log q_0(y\mid h).
\label{eq:raw-advantage}
\end{equation}
We omit the conditioning on $h$ below. Positive feedback reinforces the sampled token through the clipped sampled-token objective; negative feedback activates set supervision. Calibration changes only the reference used by the negative branch, not raw routing or positive reinforcement. All reference quantities are detached during optimization.

Calibration compares teacher and student spread on the same candidate set. Construct $C=S\cup\{y\}$, where $S=\operatorname{Top}_{K}(p_T)$ and $K=16$, with token identities deduplicated. Including $y$ represents the sampled action even outside the teacher head. Following the distinction between score relations and magnitude in distillation~\citep{logitstandardization}, let $\sigma_C(p)$ be the unweighted population standard deviation of $\{\log p(i):i\in C\}$. Normalization adds a common offset, so this equals the corresponding logit spread. We use
\begin{equation}
\alpha=\operatorname{clip}_{[0.25,4]}
 \left(\frac{\sigma_C(q_0)}{\sigma_C(p_T)}\right)
\label{eq:scale}
\end{equation}
and, with $M_C=\sum_{i\in C}p_T(i)$, construct
\begin{equation}
p^\star(i)=M_C\frac{p_T(i)^\alpha}
 {\sum_{j\in C}p_T(j)^\alpha},\quad i\in C.
\label{eq:target}
\end{equation}
The positive power preserves candidate ordering and total mass on $C$. Depending on the relative spreads, it sharpens or softens the teacher reference. Invalid estimates or near-zero teacher spread use $\alpha=1$. For fixed candidates, candidate mass, student and raw routing, a concentration exponent $\beta$ multiplies teacher spread by $\beta$ and divides the recalibrated coefficient by $\beta$. The effects cancel when both coefficients are nondegenerate and unclipped.

At a raw negative position, the calibrated reference selects
\begin{equation}
D=\{i\in S:p^\star(i)>q_0(i)\}.
\label{eq:deficit}
\end{equation}
For nonempty $D$, its target mass is $P=\sum_{i\in D}p^\star(i)>q_0(D)$: each selected token contributes a positive deficit. Selection remains confined to the teacher head. The sampled token enters $D$ if it belongs to $S$ and its calibrated probability exceeds $q_0(y)$. Raw negative feedback activates this set-mass constraint without requiring $y$ to be excluded. Empty sets contribute zero.

\subsection{Matching corrective probability mass}
\begin{figure}[t]
  \centering
  \includegraphics[width=\columnwidth]{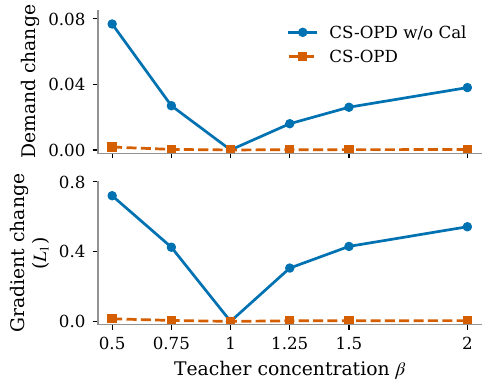}
  \caption{Calibration reduces sensitivity to teacher concentration. Top: demand change
  $|R_\beta-R_1|$, where $R_\beta=P_\beta-q_0(D_\beta)$.
  Bottom: negative-logit gradient change $\lVert g^-_\beta-g^-_1\rVert_1$.
  The perturbation preserves candidate identities and mass, with the student and raw route
  fixed. Calibration clipping and fallback are included.
  Means are question-balanced on a separate MATH-500 prefix bank.}
  \label{fig:concentration-current}
\end{figure}

With $D$ and $P$ fixed during the update, the trainable student supplies $Q=\sum_{i\in D}q_\theta(i)$. CS-OPD minimizes the Bernoulli discrepancy
\begin{equation}
\begin{split}
\ell_-&=B(P,Q)=\KL(\Ber(P)\|\Ber(Q))\\
&=P\log\frac{P}{Q}+(1-P)\log\frac{1-P}{1-Q}.
\end{split}
\label{eq:negative-loss}
\end{equation}
The objective is minimized at the teacher-derived mass $Q=P$. Its derivative with respect to $Q$ is $(Q-P)/[Q(1-Q)]$, which changes sign when the student crosses the target; the selected-support objective $-\log Q$ instead favors unit mass. The student is normalized over $V$, so $1-Q$ covers the full complement $V\setminus D$. Negative $a$ supplies the routing decision, and its magnitude does not weight this loss. Redistributing probability within either part leaves the loss unchanged when $Q$ is fixed.

\begin{table*}[t]
\centering
\footnotesize
\setlength{\tabcolsep}{3pt}
\begin{tabular}{@{}lrrrrr@{}}
\toprule
Method & \shortstack{AMC2023\\Avg@8 / Pass@8} & \shortstack{MATH-500\\Avg@8 / Pass@8} & \shortstack{MinervaMath\\Avg@8 / Pass@8} & \shortstack{AIME2024\\Avg@32 / Pass@8} & \shortstack{Average\\Avg / Pass@8} \\
\midrule
\multicolumn{6}{@{}l@{}}{\textbf{Qwen3-4B-Instruct-2507 $\rightarrow$ Qwen3-1.7B-Base}} \\
\midrule
Base (initial student) & 16.88 / 50.00 & 24.30 / 70.40 & 6.34 / 25.37 & 1.77 / 9.65 & 12.32 / 38.86 \\
Vanilla OPD & 23.75 / 57.50 & 42.53 / 80.00 & 11.63 / \underline{34.93} & 3.33 / 15.18 & 20.31 / 46.90 \\
AOPD (adapted) & \underline{29.38} / \underline{67.50} & 48.48 / \textbf{81.20} & 13.01 / 34.19 & \underline{3.92} / \underline{16.67} & 23.69 / \underline{49.89} \\
CS-OPD w/o Cal & 27.50 / 65.00 & \underline{48.95} / 80.40 & \textbf{14.84} / 34.56 & 3.54 / 15.33 & \underline{23.71} / 48.82 \\
CS-OPD & \textbf{29.69} / \textbf{72.50} & \textbf{51.90} / \underline{80.80} & \underline{14.15} / \textbf{35.29} & \textbf{4.79} / \textbf{17.55} & \textbf{25.13} / \textbf{51.54} \\
\midrule
\multicolumn{6}{@{}l@{}}{\textbf{Qwen3-4B $\rightarrow$ Qwen3-0.6B-Base}} \\
\midrule
Base (initial student) & 5.63 / 27.50 & 6.30 / 35.20 & 2.99 / 17.28 & 0.52 / 3.79 & 3.86 / 20.94 \\
Vanilla OPD & 5.31 / 25.00 & 8.18 / 42.20 & 3.13 / 16.91 & 0.31 / 1.97 & 4.23 / 21.52 \\
AOPD (adapted) & \underline{19.06} / \underline{50.00} & \underline{40.70} / 69.40 & 8.27 / 22.43 & \underline{1.25} / \underline{7.12} & 17.32 / 37.24 \\
CS-OPD w/o Cal & 18.44 / \underline{50.00} & \textbf{41.60} / \textbf{72.00} & \textbf{8.96} / \textbf{23.90} & 1.15 / 5.98 & \underline{17.54} / \underline{37.97} \\
CS-OPD & \textbf{21.25} / \textbf{52.50} & \textbf{41.60} / \underline{70.20} & \underline{8.73} / \underline{23.53} & \textbf{1.77} / \textbf{10.27} & \textbf{18.34} / \textbf{39.12} \\
\bottomrule
\end{tabular}
\caption{Accuracy (\%) for the two Base-student pairs. Results for trained methods are averaged over three random seeds. Each benchmark reports Avg / Pass@8; Average weights benchmarks equally for each metric. Bold and underline mark the best and second-best scores per metric within each pair, including ties.}
\label{tab:main}
\end{table*}

This partial constraint has an information-projection interpretation~\citep{csiszar1975}. For a strictly positive distribution $q$, a nonempty proper set $D$, and $0<P<1$, write $Q=q(D)$. Then
\begin{equation}
\min_{t:\,t(D)=P}\KL(t\|q)=B(P,Q).
\label{eq:mass-projection}
\end{equation}
The minimizing reference assigns $t_i^\dagger=Pq_i/Q$ inside $D$ and $t_i^\dagger=(1-P)q_i/(1-Q)$ outside, preserving both conditionals of the fixed $q$. Minimizing $B$ over freely varying student distributions requires only $Q=P$ and leaves both conditionals unspecified. Thus $p^\star$ supplies tokenwise comparisons when constructing $D$; once $D$ is fixed, it enters the negative loss only through $P$. The fitted constraint retains aggregate demand without an additional teacher-allocation requirement.

For a fixed reference, the local logit gradient tracks the remaining mass error. With $q_\theta=\operatorname{softmax}(z)$, define $s_i=q_\theta(i)/Q$ inside $D$ and $v_i=q_\theta(i)/(1-Q)$ outside. The gradient is $(Q-P)s_i$ inside and $(P-Q)v_i$ outside, with exact norm $\|\nabla_z B\|_1=2|P-Q|$. An infinitesimal logit descent step increases set mass at $q_\theta=q_0$, and the gradient vanishes when $Q=P$. The current student conditionals distribute this correction across tokens: members with greater conditional probability receive larger logit updates. Appendix~\ref{app:derivations} derives the projection and gradient properties.

Each rollout refreshes the reference. Both branches retain the original response-token denominator, including zero-contribution positions; token losses are averaged within each response and then across the batch. The clipped positive objective is specified in Appendix~\ref{app:training-objective}.

\section{Experimental Setup}
\label{sec:setup}

\paragraph{Models and training.}
We evaluate two Qwen3 teacher--student pairs~\citep{qwen3}: Qwen3-4B-Instruct-2507 $\rightarrow$ Qwen3-1.7B-Base, and Qwen3-4B $\rightarrow$ Qwen3-0.6B-Base. All methods train directly from Base weights on 17,917 DAPO-Math-17K prompts~\citep{dapo}, without SFT warm-start or outcome rewards. Within each pair, Vanilla OPD, AOPD (adapted) and CS-OPD use the same training and evaluation protocol. The main comparison uses one epoch, corresponding to 67 updates for the primary pair, with an 8,192-token cap and learning rate $10^{-6}$.

\paragraph{Methods.}
Table~\ref{tab:main} compares the initial Base student, Vanilla OPD, AOPD (adapted), CS-OPD and CS-OPD w/o Cal. Vanilla OPD uses detached sampled teacher--student log ratios as advantages. AOPD (adapted) replaces the negative branch with tokenwise teacher-head forward-KL guidance on negative positions. CS-OPD instead uses calibrated Bernoulli mass supervision. CS-OPD w/o Cal sets $\alpha=1$, leaving routing, positive feedback and aggregation unchanged.

\paragraph{Evaluation.}
We evaluate on AMC2023, MATH-500~\citep{math}, MinervaMath and AIME2024. Following KAT's sampling budgets~\citep{kat}, we generate 32 responses per question for AIME2024 and eight for the other benchmarks. We report mean sampled correctness (Avg) and Pass@8, with an equal-weight average across benchmarks for each metric. Accuracy values and differences use the 0--100 percentage scale; differences denote absolute changes. Metric definitions and decoding settings are provided in Appendices~\ref{app:metrics} and~\ref{app:configuration}.

\paragraph{Component studies.}
Calibration and supervision-granularity ablations use the primary teacher--student pair and training configuration. Their MATH-500 accuracy evaluations follow the main comparison's prompt, decoding and grading protocol. Accuracy intervals pair methods by question. Training curves track the first 90 updates. Additional summaries use steps 1--67 of recorded trajectories for both Base pairs, measuring relative gradient-norm fluctuations, capped-token share, negative-branch coverage and reference changes.

\section{Results and Analysis}
\label{sec:results}

\subsection{Main results}

\paragraph{CS-OPD improves both Base students.}
CS-OPD outperforms Vanilla OPD on all four benchmarks for both pairs (Table~\ref{tab:main}), raising average accuracy from 20.31\% to 25.13\% for the 1.7B student and from 4.23\% to 18.34\% for the 0.6B student. These correspond to absolute gains of 4.82\% and 14.11\%.

CS-OPD also yields absolute gains in average accuracy of 1.44\% and 1.02\% over AOPD (adapted), leading it in Avg on all four benchmarks for both students. Thus, its advantage extends beyond sampled-token feedback to a baseline with explicit teacher-head guidance.

\paragraph{Calibration complements mass supervision.}
CS-OPD achieves the highest four-benchmark Avg in both pairs. Calibration contributes absolute gains of 1.42\% and 0.80\%, respectively. CS-OPD also achieves the highest four-benchmark Pass@8 in both pairs: 51.54\% for 1.7B and 39.12\% for 0.6B, compared with 48.82\% and 37.97\% for CS-OPD w/o Cal. We next examine reference calibration, the choice of negative objective and within-set supervision.

\subsection{Effect of reference calibration}
\label{sec:event-mechanism}

The concentration diagnostic shows that calibration reduces reference sensitivity (Figure~\ref{fig:concentration-current}). We next test whether this component also improves accuracy after training.

\begin{figure}[t]
\centering
\includegraphics[width=\columnwidth]{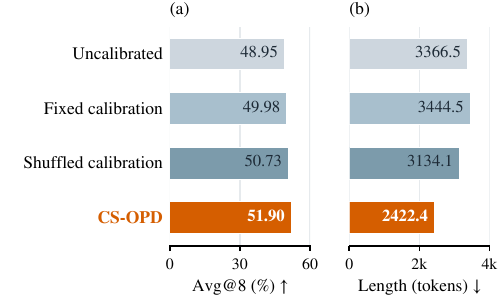}
\caption{Effect of reference calibration for the 1.7B-Base student: MATH-500 Avg@8 (left) and mean response length (right).
All variants use mass supervision; Uncalibrated is CS-OPD w/o Cal, and CS-OPD uses local calibration.}
\label{fig:calibration-controls}
\end{figure}

Using the primary-pair training protocol and MATH-500 accuracy evaluation from Section~\ref{sec:setup}, we compare four calibration rules with mass supervision and routing held fixed (Figure~\ref{fig:calibration-controls}). Uncalibrated is CS-OPD w/o Cal; Fixed calibration uses a coefficient estimated from initial training prefixes; Shuffled calibration permutes local coefficients among negative positions within response-length bins; and CS-OPD uses the local coefficient. CS-OPD reaches 51.90\% on MATH-500, compared with 48.95\% for Uncalibrated, 49.98\% for Fixed calibration and 50.73\% for Shuffled calibration. All three calibration rules improve mean accuracy over the uncalibrated reference, with CS-OPD attaining the highest point estimate. Appendix~\ref{app:fresh-calibration} provides paired comparisons.

\paragraph{Calibration changes the training reference.}
Across the first 67 updates of the recorded CS-OPD trajectories, the mean coefficient is 1.153 for 1.7B and 1.132 for 0.6B. The corresponding raw--calibrated deficit-set Jaccard similarities are 0.613 and 0.653, averaged within responses over all valid positions. Calibration therefore changes which alternatives receive corrective support on visited prefixes. Together with the accuracy ablation, these measurements connect reference adaptation to the behavior of the trained student.

\subsection{Effect of negative-objective design}
\label{sec:mass-shape-results}

\begin{figure}[t]
\centering
\includegraphics[width=\columnwidth]{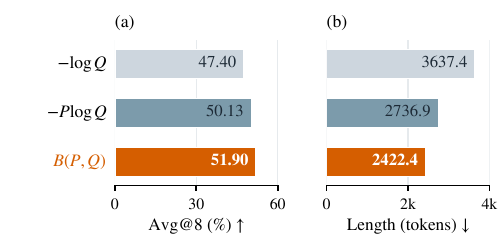}
\caption{Negative-objective ablation for the 1.7B-Base student on MATH-500: Avg@8 (a) and mean response length (b). $B(P,Q)$ is the CS-OPD Bernoulli objective.}
\label{fig:negative-objective}
\end{figure}

\begin{figure*}[t]
\centering
\includegraphics[width=\textwidth]{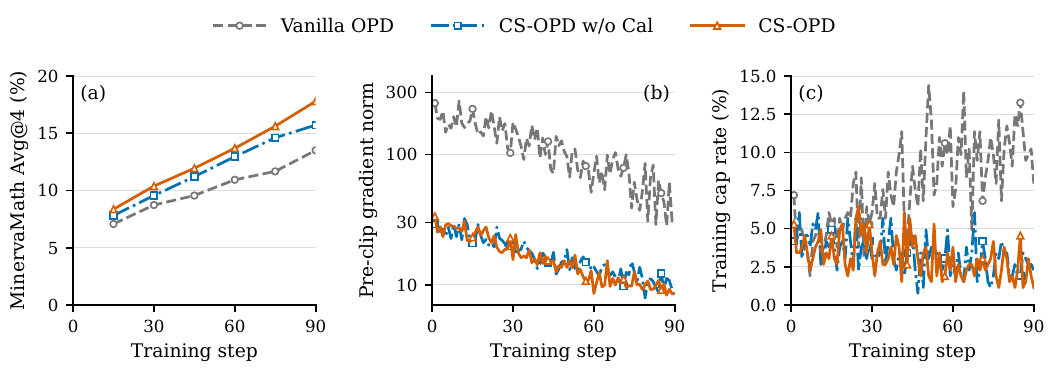}
\caption{Early training dynamics of Qwen3-1.7B-Base during the first 90 updates.
(a) MinervaMath Avg@4; (b) pre-clipping gradient norm (log scale);
(c) fraction of rollouts reaching the 8,192-token cap.
All panels follow the same runs without smoothing.}
\label{fig:training-dynamics}
\end{figure*}

\paragraph{Matching the teacher-derived mass.}
We compare $B(P,Q)$ with $-P\log Q$ and $-\log Q$ as the negative objective. With the event fixed and $P>0$, both log objectives favor $Q\to1$, while Bernoulli targets $Q=P$. The factor $P$ scales the weighted loss. In Figure~\ref{fig:negative-objective}, Bernoulli reaches 51.90\% Avg@8, exceeding the weighted and unweighted log objectives by 1.77 and 4.50 percentage points, respectively. Mean response length falls to 2,422.4 tokens, compared with 2,736.9 and 3,637.4 for the two log objectives. Matching the requested mass thus achieves the strongest accuracy and shortest responses in this comparison.

\paragraph{Additional within-set constraints.}
We next test whether matching the teacher's within-set allocation improves task performance beyond mass supervision. We add conditional matching through $J_D=\KL(p^\star(\cdot\mid D)\|q(\cdot\mid D))$, using either a fixed weight, $B+0.1J_D$, or the chain-rule weight, $B+PJ_D$. The latter corresponds to KL over individual event members and one merged complement category.

\begin{table}[t]
\centering
\small
\setlength{\tabcolsep}{3pt}
\begin{tabular}{@{}lrrrr@{}}
\toprule
Objective & $|Q-P|$ & $B$ & $J_D$ & Avg@8 \\
\midrule
$B$ & 0.572 & 1.689 & 1.128 & 51.90 \\
$B+0.1J_D$ & 0.574 & 1.705 & 1.089 & 50.98 \\
$B+PJ_D$ & 0.582 & 1.757 & 0.951 & 48.50 \\
\bottomrule
\end{tabular}
\caption{Teacher-target fit versus MATH-500 accuracy (Avg@8, \%). Mass error $|Q-P|$, event KL $B$ and within-set KL $J_D$ use fixed reference events; smaller values indicate closer fit. KL values are in nats. Protocol: Appendix~\ref{app:fit-measurement}.}
\label{tab:mechanism-fit}
\end{table}

Mass-only supervision achieves the highest accuracy and best mass fit among the three variants (Table~\ref{tab:mechanism-fit}). The mass-weighted objective reduces conditional KL from 1.128 to 0.951, yet lowers accuracy from 51.90\% to 48.50\%; the weaker penalty reaches 50.98\%. Both penalties increase mass error. The observed gains therefore favor concentrating the negative objective on collective coverage while allowing the student to choose its internal allocation. Paired accuracy intervals are reported in Appendix~\ref{app:fresh-allocation}.

\paragraph{Broad coverage of negative feedback.}
In the same 67-update CS-OPD traces, negative feedback covers 44.8\% and 59.9\% of valid positions for 1.7B and 0.6B. Among these routed positions, 99.81\% and 99.95\% yield a nonempty deficit set, containing 8.08 and 8.91 candidates on average. Set supervision therefore supplies corrective alternatives at almost every negative-feedback position across both model pairs.

\subsection{Early training dynamics}
\label{sec:minerva-trajectory}
\label{sec:training-traces}

Figure~\ref{fig:training-dynamics} compares accuracy, gradient magnitude and truncation during the first 90 updates. Both mass-based methods exceed Vanilla in MinervaMath accuracy at every evaluated checkpoint (a), while exhibiting lower pre-clipping gradient norms (b) and fewer capped rollouts (c). The accuracy advantage accompanies more moderate gradient magnitudes and less truncation throughout this early-training window.

\begin{table}[t]
\centering
\small
\begin{tabular}{llrr}
\toprule
Student & Method & $J_g$ & $W_{\rm cap}$ (\%)\\
\midrule
1.7B & Vanilla OPD & 0.251 & 35.69\\
 & CS-OPD & \textbf{0.121} & \textbf{23.72}\\
\midrule
0.6B & Vanilla OPD & 0.236 & 57.89\\
 & CS-OPD & \textbf{0.116} & \textbf{42.99}\\
\bottomrule
\end{tabular}
\caption{One recorded trajectory per method and pair. $J_g$: median adjacent-step log-norm change over steps 11--67. $W_{\rm cap}$: generated-token share in rollouts reaching 8,192 tokens, over steps 1--67.}
\label{tab:training-signals}
\end{table}

\paragraph{Smoother relative gradient magnitudes.}
We summarize adjacent-step fluctuations as $J_g=\operatorname{median}_t|\log(g_{t+1}/g_t)|$, where $g_t$ is the full objective's pre-clipping parameter-gradient norm. Over steps 11--67, excluding warm-up, CS-OPD reduces $J_g$ by 51.8\% and 50.8\% relative to Vanilla for 1.7B and 0.6B (Table~\ref{tab:training-signals}). The statistic is invariant to constant rescaling, capturing relative smoothness across objectives with different gradient magnitudes. For 1.7B, both mass objectives have lower $J_g$ than Vanilla's 0.251: 0.096 for Uncalibrated and 0.121 for CS-OPD. CS-OPD combines this smoother profile with the strongest average task accuracy.

\paragraph{Less generation concentrated in capped rollouts.}
Response cap rate weights short and long trajectories equally. We additionally measure $W_{\rm cap}$, the fraction of all generated training tokens belonging to rollouts that reach the 8,192-token cap. Through step 67, this share falls from 35.69\% to 23.72\% for 1.7B and from 57.89\% to 42.99\% for 0.6B. Across both pairs, CS-OPD shifts generation toward responses that finish within the training cap, alongside its smoother gradient profile and higher task accuracy.

\section{Discussion}
\label{sec:discussion}

\paragraph{Teacher-directed correction with allocation freedom.}
Negative feedback should specify both the destination and the amount of correction. CS-OPD identifies under-supported teacher alternatives and assigns them a collective target. Tokenwise comparisons construct the deficit set, but optimization uses only its total reference mass, separating the information needed to locate a correction from the constraints needed to apply it.

\paragraph{Collective coverage as the learning target.}
Matching set mass admits a family of student distributions that share the requested coverage while differing in their internal allocation. The controls in Table~\ref{tab:mechanism-fit} show the practical value of this freedom: mass-only supervision achieves both the best aggregate fit and the highest accuracy, while conditional penalties improve teacher-allocation fit. The advantage lies in which aspect of the teacher signal the student learns to reproduce. Our results favor collective coverage as the focus of negative supervision.

\paragraph{Connecting target construction to task performance.}
Figure~\ref{fig:negative-objective} connects the Bernoulli objective to higher accuracy and shorter responses than the two log objectives. Together with the calibration controls, this supports two complementary choices: adapting the reference to the student's local score scale and fitting its aggregate probability demand. Each new rollout refreshes candidate selection and target mass, so teacher-directed correction follows the student's changing predictions. The same design yields effective local likelihood updates and improved trained-student performance.

\paragraph{Related work.}
OPD research studies divergence and reward design~\citep{distillm,exopd}, relaxed imitation~\citep{reopold} and teacher--student compatibility~\citep{rethinkingopd}. CS-OPD focuses on what a corrective target must constrain. Its separation of event mass from conditional allocation relates to decoupled distillation~\citep{dkd} and relaxed probability targets~\citep{labelrelaxation}. Concurrent work TiDE~\citep{tide} combines bounded suppression of sampled excess tokens with teacher top-$K$ injection to recover deficient probability mass. Appendix~\ref{app:related-work} expands these connections.

\section{Conclusion}
\label{sec:conclusion}

We introduced CS-OPD, which turns negative teacher feedback into calibrated supervision over under-supported alternatives. Matching their collective probability gives the teacher control over coverage while preserving the student's freedom over internal allocation. CS-OPD yields absolute gains in average accuracy of 4.82\% and 14.11\% over Vanilla OPD for the 1.7B and 0.6B Base students. Component studies support both reference calibration and the Bernoulli objective, linking the design to stronger local likelihood updates, higher accuracy and shorter responses. Training trajectories further show smoother relative gradient magnitudes and a smaller token share in capped rollouts. These results establish calibrated set supervision as an effective way to learn from negative feedback in OPD.

\label{paper:body-end}
\section*{Limitations}

\paragraph{Evaluation scope.}
Our main evaluation covers two Qwen3 Base students on mathematical reasoning, supplemented by instruction-tuned and reasoning-distilled initializations. These pairs use different teachers and students, so their comparison does not isolate model-size or initialization effects. Component analyses focus on the 1.7B pair; their paired-question intervals condition on the evaluated checkpoints and use no multiple-comparison correction. Broader model families, domains and training budgets provide natural extensions.

\paragraph{Teacher reliability and diagnostic scope.}
Calibration aligns score spread and relies on the teacher's guidance. Exact concentration invariance requires fixed candidates, candidate mass, student and raw routing, with nondegenerate, unclipped coefficients. The fixed-checkpoint probes assess local answer-likelihood transfer; answer discrimination and generated-answer accuracy are separate outcomes. Conditional-matching controls change both allocation fit and mass fit, leaving their separate causal contributions to be resolved.

\paragraph{Training dynamics and computational efficiency.}
The projection and gradient results characterize a fixed-reference objective. Although the loss leaves within-set proportions unconstrained, shared parameter updates can still alter them. Extending this analysis to coupled neural updates is an open direction. The training summaries describe pre-clipping gradient magnitudes and generation lengths; optimizer-update variance and end-to-end computational benefits require separate measurements.

\section*{Ethical Considerations}
The study uses mathematical reasoning prompts and publicly available language-model checkpoints. Training uses teacher probability feedback without human-subject experiments. The selected deficit set expresses a relative probability comparison, not a guarantee of factual or mathematical correctness. The results concern benchmark reasoning and do not establish reliability in safety-critical applications.

\bibliography{references}
\appendix
\section{Implementation and Experimental Protocol}
\label{app:reproducibility}

\subsection{Reference construction at student prefixes}
At each update, the rollout student $q_0$ generates a response to a training prompt. The frozen teacher $p_T$ scores the resulting prefixes, and the trainable student $q_\theta$ fits the targets constructed from these scores. The distinction between $q_0$ and $q_\theta$ is temporal: $q_0$ records the distribution that generated the current batch, while $q_\theta$ is the distribution differentiated during optimization. Teacher scores and rollout-student scores refer to the same prefix and token identities.

At a prefix $h$, let $y$ be the sampled token. We first compute the raw sampled feedback
\begin{equation}
 a(h,y)=\log p_T(y\mid h)-\log q_0(y\mid h).
 \label{eq:app-raw-feedback}
\end{equation}
Its sign determines the branch. Positive feedback reinforces the sampled token. Negative feedback invokes set supervision. Calibration acts on the reference used to construct this set; it does not change the branch assignment or the positive-feedback coefficient. This keeps the decision about the sampled token separate from the construction of corrective alternatives.

\paragraph{Candidate identities.}
The teacher supplies its top-$K$ token identities $S$, with $K=16$. Both models are scored on the union $C=S\cup\{y\}$. The sampled token appears once if it already belongs to $S$, and adds one candidate otherwise. Thus, each position uses at most 17 distinct candidates. Deduplication is necessary for both the spread estimate and the candidate-mass calculation: counting a sampled token twice would change its contribution to both quantities.

We estimate scale from the population standard deviation of log probabilities over $C$. For $u_i=\log p_T(i\mid h)$, define
\begin{equation}
 \bar u_C=\frac{1}{|C|}\sum_{i\in C}u_i,
 \qquad
 \sigma_T^2=\frac{1}{|C|}\sum_{i\in C}(u_i-\bar u_C)^2.
 \label{eq:candidate-spread}
\end{equation}
The student spread $\sigma_0$ uses the same token identities and denominator, replacing $u_i$ by $\log q_0(i\mid h)$. These are unweighted statistics across candidates, rather than expectations weighted by either model's probabilities. The clipped ratio $\alpha=\clip_{[0.25,4]}(\sigma_0/\sigma_T)$ therefore compares the two models on a common support.

\paragraph{Calibrated reference.}
Let $M_C=\sum_{i\in C}p_T(i\mid h)$. We apply the power transformation and restore this original mass:
\begin{equation}
 p_i^\star=M_C\frac{p_T(i\mid h)^\alpha}
 {\sum_{j\in C}p_T(j\mid h)^\alpha},\quad i\in C.
 \label{eq:app-calibrated-construction}
\end{equation}
The teacher head supplies the possible corrective alternatives, while the sampled token helps set their local scale. If $y\notin S$, it participates in calibration but is excluded from the deficit event. In particular, the preserved quantity is the mass of $C$, which can differ from the mass of $S$.

The event and its target are
\begin{equation}
 D=\{i\in S:p_i^\star>q_0(i\mid h)\},
 \qquad P=\sum_{i\in D}p_i^\star.
 \label{eq:app-event-construction}
\end{equation}
Membership uses a strict inequality. An empty event contributes zero loss. A nonempty event is stored as token identities together with the scalar $P$; these remain fixed while the current student computes $Q=q_\theta(D\mid h)$. Only teacher-supported alternatives that are underrepresented relative to the calibrated reference enter the event.

\subsection{On-policy update}
\label{app:training-objective}
CS-OPD samples responses from the rollout student $q_0$ and evaluates the teacher at the visited prefixes. The teacher scores, rollout scores, raw feedback $a$, branch assignments and event targets $D,P$ are detached during each update. Only the current student $q_\theta$ receives gradients. For positive feedback, we use a clipped importance-ratio objective~\citep{ppo}:
\begin{equation}
\begin{split}
 r_\theta&=\exp\!\left[\clip_{[-20,20]}
 (\log q_\theta(y)-\log q_0(y))\right],\\
 \ell_+&=-a\min\{r_\theta,
 \clip_{[1-\epsilon,1+\epsilon]}(r_\theta)\}.
\end{split}
\label{eq:positive}
\end{equation}
The token loss is $\ell_+$ when $a>0$, $B(P,Q)$ when $a<0$ and $D$ is nonempty, and zero otherwise. With batch size $N$ and valid-response mask $m_{bt}$, the training objective is
\begin{equation}
\mathcal L=\frac1N\sum_{b=1}^{N}
\frac{\sum_t m_{bt}\ell(h_{bt},y_{bt})}
 {\max(1,\sum_t m_{bt})}.
\label{eq:cal-loss}
\end{equation}
Zero-contribution tokens remain in the response denominator. Each new rollout refreshes the reference. Training uses no answer reward, reference-policy KL regularizer, entropy bonus or conditional-imitation term; inference requires only the student.

The negative loss is not weighted by $|a|$: raw feedback selects the branch, while the event-mass error determines correction strength. Averaging over all valid tokens, rather than active events alone, preserves the relative weighting of positive, negative and zero-contribution positions.

\paragraph{One training update.}
The complete computation follows five steps:
\begin{enumerate}
 \item Sample one response per prompt from $q_0$, retaining sampled-token log probabilities and the valid-response mask.
 \item Score visited prefixes with the teacher; collect its top-$K$ identities and the sampled-token score. Obtain rollout-student scores on these same identities.
 \item Compute raw feedback and branch masks. For negative positions, construct the calibrated reference, deficit event and target mass from detached scores.
 \item Evaluate $q_\theta$ on the sampled responses. Apply the clipped sampled-token objective on positive positions and Bernoulli event KL on active negative positions.
 \item Average over valid tokens within each response, then over responses, and update the student. Use the updated student for the next rollout.
\end{enumerate}
The teacher provides token probabilities throughout this procedure. Neither answer correctness nor benchmark labels enter target construction. Refreshing the rollout changes the visited prefixes and reference scores together, so the next batch adapts the corrective target to the new student.

\subsection{Numerical implementation}
\label{app:numerical-implementation}
Calibration uses FP32 log probabilities and deduplicated token identities. A candidate contributes to the scale statistic only when its teacher and rollout-student scores are finite and its response position is valid. Fewer than two valid pairs, nonfinite dispersion or teacher dispersion at most $10^{-6}$ triggers $\alpha=1$; otherwise the spread ratio is clipped to $[0.25,4]$. At $\alpha=1$, the implementation uses the original teacher scores directly. Thus, CS-OPD w/o Cal bypasses the power transformation exactly.

For a valid candidate, the calibrated log probability can be evaluated as
\begin{equation}
 \begin{split}
 \log p_i^\star={}&\log M_C+\alpha\log p_T(i)\\
 &-\operatorname{LSE}_{j\in C}\!\left(\alpha\log p_T(j)\right),
 \end{split}
 \label{eq:calibration-log-space}
\end{equation}
where $\operatorname{LSE}$ denotes log-sum-exp and the prefix is suppressed. Duplicate packed entries receive the score of their unique token identity. Event membership is then computed using the detached calibrated and rollout-student scores.

\paragraph{Full-vocabulary event probability.}
The current student is normalized over the full vocabulary before event probabilities are gathered. Consequently,
\begin{equation}
 \log Q=\operatorname{LSE}_{i\in D}\log q_\theta(i\mid h)
\end{equation}
retains the probability of the event under the language model. Renormalizing the gathered logits on $D$ would force $Q=1$ and remove the quantity the objective is intended to learn. The complementary probability $1-Q$ includes every vocabulary item outside $D$, including tokens outside the teacher head. Its value is obtained without enumerating this complement in the target representation.

For $x=\log Q<0$, write $L(x)=\log(1-e^x)$. Stable complement evaluation uses
\begin{equation}
 L(x)=
 \begin{cases}
 \log1p(-e^x),&x<-\log 2,\\
 \log(-\operatorname{expm1}(x)),&x\geq-\log 2.
 \end{cases}
 \label{eq:stable-complement}
\end{equation}
The forward argument is capped at minus FP32 machine epsilon with a straight-through derivative to avoid a singular log complement at the floating-point boundary. Target mass is bounded to $[0,1]$ for numerical evaluation. These safeguards handle finite precision; the derivations below use interior probabilities and exact arithmetic.

\subsection{Training and decoding}
\label{app:configuration}
Within each Base-student pair, Vanilla OPD, AOPD (adapted), CS-OPD and CS-OPD w/o Cal use the same training and evaluation protocol: initialization, training data, optimization budget, rollout settings, decoding and answer scoring. Methods differ in their distillation objectives and corrective-target construction.

The primary student, Qwen3-1.7B-Base, learns from Qwen3-4B-Instruct-2507 without SFT warm-start. DAPO-Math-17K contains 17,917 prompts. A batch size of 264 with the incomplete final batch dropped yields 67 updates per epoch. Prompts request stepwise reasoning and a boxed answer, with thinking disabled. Table~\ref{tab:configuration} summarizes training and decoding.

\paragraph{Hardware and software.}
Our on-policy distillation implementation is built on VeRL, with PyTorch FSDP for distributed student optimization and Ray for worker orchestration. Experiments run on a single node with four NVIDIA A100 80GB PCIe GPUs. During training, three GPUs are allocated to the student workers and one to teacher inference. We use vLLM (v0.8.5) for student rollouts, teacher scoring of student-generated prefixes, and evaluation-time generation. Student optimization uses BF16 precision.

\begin{table}[t]
\centering\small
\begin{tabular}{@{}lll@{}}
\toprule
Setting & Training & Evaluation\\
\midrule
Responses/prompt & 1 & 8 (AIME: 32)\\
Temperature / top-$p$ & 1.0 / 1.0 & 0.7 / 0.95\\
Top-$k$ sampling & Disabled & Disabled\\
Prompt/response cap & 1,024 / 8,192 & --- / 31,744\\
Stopping & Native EOS & 151643, 151645\\
Learning rate & $10^{-6}$ & ---\\
Warmup updates & 10 & ---\\
PPO epochs/batch & 1 & ---\\
Ratio clip $\epsilon$ & 0.2 & ---\\
Teacher head $K$ & 16 & ---\\
\bottomrule
\end{tabular}
\caption{Training and evaluation configuration. Teacher-head size $K$ controls the candidate set.}
\label{tab:configuration}
\end{table}

The same prompt format is applied to student rollouts and teacher scoring. The teacher evaluates student-generated prefixes rather than supplying an offline set of reference solutions. Training uses one response per prompt and one optimization epoch per batch. The 8,192-token training response cap and the 31,744-token evaluation cap serve different stages of the procedure; evaluation allows longer completions than training.

\subsection{Accuracy and benchmark aggregation}
\label{app:metrics}
\label{app:main-provenance}
We score mathematical answers with \texttt{grade\_answer\_verl}. AMC2023, MATH-500 and MinervaMath contain 40, 500 and 272 questions, respectively, with eight responses each; AIME2024 contains 30 questions with 32 responses each. For benchmark $b$ with $n_b$ questions, $k_b$ responses per question and correctness indicator $c_{jk}\in\{0,1\}$, accuracy is
\begin{equation}
 A_b=\frac{100}{n_b}\sum_{j=1}^{n_b}
 \left(\frac{1}{k_b}\sum_{k=1}^{k_b}c_{jk}\right).
 \label{eq:avg-k-definition}
\end{equation}
Avg@$k$ measures mean sampled correctness. It does not select the best answer among $k$ attempts. Keeping all responses for each question also defines the unit used by the paired bootstrap in the component study.

Pass@8 measures success within eight attempts. For a question with $n\geq8$ sampled responses and $c$ correct responses, we use $1-\binom{n-c}{8}/\binom{n}{8}$ and average across questions, taking $\binom{n-c}{8}=0$ when $n-c<8$. With eight responses this reduces to the fraction of questions solved at least once; with 32 responses on AIME2024 it estimates eight-attempt success rather than reporting Pass@32.

The four-benchmark summary is
\begin{equation}
 A_{\rm suite}=\frac14\sum_{b=1}^4 A_b.
 \label{eq:suite-average}
\end{equation}
Each benchmark has equal weight, regardless of its question count or sampling budget. We apply this summary separately to Avg and Pass@8. Means and absolute accuracy differences are computed before rounding and displayed as percentages to two decimal places.

For trained methods in Table~\ref{tab:main}, results are averaged over three training runs with different random seeds. The Base rows evaluate the initial, untrained checkpoints. Benchmark metrics are computed within each run before averaging across runs.

\subsection{Baselines}
\label{app:baseline-implementation}
Vanilla OPD uses the detached sampled teacher--student log ratio at every valid response position. CS-OPD w/o Cal sets $\alpha=1$ and keeps CS-OPD's raw routing, positive feedback, event construction and mass objective. The AOPD (adapted) comparator replaces the negative branch with a sum of teacher-weighted forward-KL terms, $\sum_{i\in S}p_T(i)\log(p_T(i)/q_\theta(i))$, over the teacher's top-$K$ support. The head sum has no renormalization, $1/K$ factor or complement bucket, following the code's summed-loss convention rather than the normalized form displayed in the published equation.

AOPD (adapted) uses the same teacher-head size, $K=16$, as CS-OPD in the main experiments. It trains directly from the Base checkpoint without the SFT warm-start used in the published recipe~\citep{aopd}. Apart from the negative-branch objective, it shares CS-OPD's exact configuration: the same initialization, training data, optimization budget, rollout settings, decoding and answer scoring.

\section{Derivations}
\label{app:derivations}
We derive the properties of the calibrated reference and the event objective separately. Calibration determines the reference distribution from which $D$ and $P$ are constructed. Event supervision then fits the single constraint $q_\theta(D)=P$. Throughout, we fix one prefix, suppress its notation and evaluate probabilities in real arithmetic. Reference quantities are detached when differentiating the student objective.

\subsection{Candidate mass and scale invariance}
\label{app:scale-proof}
For positive candidate probabilities $p_i=p_T(i)$, fix the deduplicated set $C$ and $M=\sum_{i\in C}p_i$. The calibrated target
\begin{equation}
 p_i^\star=M\frac{p_i^\alpha}{\sum_{j\in C}p_j^\alpha}
 \label{eq:app-target}
\end{equation}
sums to $M$ and preserves candidate ranks for $\alpha>0$. The normalization applies to $C=S\cup\{y\}$, so the resulting reference can depend on the sampled token and can redistribute mass between $S$ and $y$.

\paragraph{Mass and ordering.}
Summing Equation~\ref{eq:app-target} gives
\begin{equation}
 \sum_{i\in C}p_i^\star
 =M\frac{\sum_{i\in C}p_i^\alpha}{\sum_{j\in C}p_j^\alpha}=M.
\end{equation}
For any two candidates $i,j$,
\begin{equation}
 \frac{p_i^\star}{p_j^\star}=\left(\frac{p_i}{p_j}\right)^\alpha,
 \qquad
 \log\frac{p_i^\star}{p_j^\star}=\alpha\log\frac{p_i}{p_j}.
 \label{eq:calibrated-odds}
\end{equation}
Thus, calibration changes the magnitude of log-odds while preserving their sign. Equal teacher scores stay equal. An exponent below one compresses score differences; an exponent above one expands them. No candidate gains or loses membership in $C$ through this transformation. Deficit membership can nevertheless change because it compares the transformed reference with a separate student distribution.

\paragraph{Spread matching within the power family.}
Write $\sigma_T=\sigma_C(p_T)>0$ and $\sigma_0=\sigma_C(q_0)\geq0$. Taking logarithms in Equation~\ref{eq:app-target} multiplies candidate log probabilities by $\alpha$ and adds a common constant, so their spread becomes $\alpha\sigma_T$. Outside the fallback regime,
\begin{equation}
 \operatorname*{arg\,min}_{\alpha\in[0.25,4]}(\alpha\sigma_T-\sigma_0)^2
 =\clip_{[0.25,4]}(\sigma_0/\sigma_T).
 \label{eq:spread-projection}
\end{equation}
The objective is strictly convex in $\alpha$, giving a unique solution within the power family. The solution matches spreads exactly when the ratio is within the bounds; zero student spread selects the lower bound. The numerical fallback handles near-zero teacher spread.

The unconstrained minimizer is $\sigma_0/\sigma_T$; projection onto the interval gives Equation~\ref{eq:spread-projection}. Calibration therefore fits one spread statistic without matching the candidate distributions or learning an additional parameter.

\paragraph{Concentration invariance.}
For a mass-preserving concentration perturbation
\begin{equation}
 \widetilde p_i=M\frac{p_i^\beta}{\sum_{j\in C}p_j^\beta},
 \qquad\beta>0,
\end{equation}
the teacher spread becomes $\beta\sigma_T$. If both estimates are positive, nondegenerate and unclipped, recomputation gives $\widetilde\alpha=\alpha/\beta$. To see the cancellation directly, let $Z_\beta=\sum_{j\in C}p_j^\beta$. The recalibrated reference is
\begin{equation}
\begin{split}
 \widetilde p_i^\star
 &=M\frac{(Mp_i^\beta/Z_\beta)^{\alpha/\beta}}
 {\sum_{j\in C}(Mp_j^\beta/Z_\beta)^{\alpha/\beta}}\\
 &=M\frac{p_i^\alpha}{\sum_{j\in C}p_j^\alpha}
 =p_i^\star.
\end{split}
 \label{eq:concentration-cancellation}
\end{equation}
The common factor cancels in the normalization, while the two exponents cancel in the relative scores. Since $q_0$ is fixed, equality of the calibrated references also gives equality of $D$ and $P$.

This invariance holds with $C,S,M,q_0$ and raw routing fixed. It describes sensitivity to teacher concentration within the candidate set. Recomputing the teacher head or the raw branch would define a different perturbation. Coefficient clipping and the numerical fallback likewise mark the boundaries of exact invariance; the concentration study evaluates their combined numerical effect.

\subsection{Teacher-derived corrective demand}
\label{app:finite-target}
The deficit rule gives a useful relation between the reference target and the rollout student. For a nonempty $D$,
\begin{equation}
 P-q_0(D)=\sum_{i\in D}\bigl(p_i^\star-q_0(i)\bigr)>0.
 \label{eq:initial-demand}
\end{equation}
Every summand is positive by construction. The reference therefore requests an increase in collective event probability at the rollout distribution. Also, $P\leq M\leq1$, since $D\subseteq C$ and calibration preserves candidate mass. With strictly positive full-vocabulary probabilities and a proper candidate set, $0<P<1$. The target leaves probability for the complement instead of assigning the entire distribution to the selected alternatives.

The target is fixed during optimization, whereas the current event mass $Q=q_\theta(D)$ can move to either side of it. The event does not become larger whenever $q_\theta$ changes within the update. This distinction permits an objective whose correction changes direction if the student exceeds $P$. A later rollout reconstructs the reference and event from the updated student.

\subsection{Event constraint and information projection}
\label{app:mass-shape-decomposition}
\label{app:projection-proof}
Let $q$ be strictly positive over $V$, $D$ a nonempty proper set, $P\in(0,1)$ and $Q=q(D)$. The Bernoulli discrepancy
\begin{equation}
 B(P,Q)=P\log\frac{P}{Q}+(1-P)\log\frac{1-P}{1-Q}
 \label{eq:eventkl}
\end{equation}
is nonnegative and vanishes exactly at $Q=P$. Its complement is all of $V\setminus D$, not merely unselected teacher-head entries. Write $s=q(\cdot\mid D)$ and $v=q(\cdot\mid\bar D)$. For any reference $t$ with $t(D)=P$, the KL chain rule gives
\begin{equation}
\begin{split}
 \KL(t\|q)={}&B(P,Q)+P\KL(t(\cdot\mid D)\|s)\\
 &+(1-P)\KL(t(\cdot\mid\bar D)\|v).
\end{split}
\end{equation}
Both conditional terms attain zero uniquely, proving Equation~\ref{eq:mass-projection} with
\begin{equation}
 t_i^\dagger=\begin{cases}P s_i,&i\in D,\\(1-P)v_i,&i\notin D.\end{cases}
 \label{eq:event-projection}
\end{equation}
The minimizing reference preserves the conditionals of $q$ and changes only the event mass. This information projection~\citep{csiszar1975} formalizes the partial target supplied by CS-OPD: minimizing $B$ requires $Q=P$ and leaves both conditionals unspecified. A shared-parameter gradient update may still change those conditionals.

\paragraph{Derivation of the decomposition.}
Write $r=t(\cdot\mid D)$ and $w=t(\cdot\mid\bar D)$. Splitting the vocabulary sum yields
\begin{equation}
\begin{split}
 \KL(t\|q)
 &=\sum_{i\in D}Pr_i\log\frac{Pr_i}{Qs_i}\\
 &\quad+\sum_{i\notin D}(1-P)w_i
 \log\frac{(1-P)w_i}{(1-Q)v_i}.
\end{split}
\end{equation}
Separating the mass ratios from the conditional ratios yields $B(P,Q)$ plus the two nonnegative conditional KL terms. They vanish at $r=s$ and $w=v$, giving the minimizing reference in Equation~\ref{eq:event-projection}. Thus, the event objective measures the least discrepancy needed to satisfy the mass constraint.

\paragraph{Target mass and conditional freedom.}
For a fixed target $P\in(0,1)$,
\begin{align}
 \frac{\partial B}{\partial Q}
 &=-\frac{P}{Q}+\frac{1-P}{1-Q}
 =\frac{Q-P}{Q(1-Q)},\label{eq:mass-derivative}\\
 \frac{\partial^2 B}{\partial Q^2}
 &=\frac{P}{Q^2}+\frac{1-P}{(1-Q)^2}>0.
\end{align}
The loss is strictly convex in the scalar $Q$, with unique minimum at $P$. This uniqueness concerns event mass. Many full-vocabulary distributions share that mass and attain the same minimum, reflecting the degrees of freedom deliberately left by set supervision.

\subsection{Gradient magnitude and correction direction}
\label{app:directed-correction}
For $q=\operatorname{softmax}(z)$, the softmax Jacobian gives
\begin{equation}
\begin{split}
 \frac{\partial Q}{\partial z_j}
 &=\sum_{i\in D}q_i\bigl(\mathbf1\{i=j\}-q_j\bigr)\\
 &=q_j\bigl(\mathbf1\{j\in D\}-Q\bigr).
\end{split}
 \label{eq:event-mass-jacobian}
\end{equation}
Combining this identity with Equation~\ref{eq:mass-derivative}, while holding $D,P$ detached, gives
\begin{equation}
 \frac{\partial B}{\partial z_j}
 =\frac{Q-P}{Q(1-Q)}q_j(\mathbf1\{j\in D\}-Q).
 \label{eq:event-gradient}
\end{equation}
Equivalently,
\begin{equation}
 g_j=\begin{cases}(Q-P)s_j,&j\in D,\\(P-Q)v_j,&j\notin D,\end{cases}
 \label{eq:corrective-gradient}
\end{equation}
All event entries have the sign of $Q-P$, and all complement entries have the opposite sign. Because both conditional distributions sum to one,
\begin{equation}
 \sum_{j\in D}|g_j|=|Q-P|,
 \qquad
 \sum_{j\notin D}|g_j|=|Q-P|.
\end{equation}
Summing the two contributions yields
\begin{equation}
 \|g\|_1=2|P-Q|\leq2.
 \label{eq:gradient-bound}
\end{equation}
With $u=\nabla_z Q$, an infinitesimal direct logit-descent step satisfies
\begin{equation}
 \left.\frac{dQ(z-\eta g)}{d\eta}\right|_{\eta=0}
 =\frac{P-Q}{Q(1-Q)}\|u\|_2^2.
 \label{eq:directed-mass-progress}
\end{equation}
Mass increases below its target and decreases above it, with gradient magnitude proportional to the remaining error. At the rollout distribution, deficit construction ensures $P>q_0(D)$; at $Q=P$, correction stops. The signed gradients also sum to zero, as expected from invariance to a common shift of all logits.

\paragraph{Scope of the gradient analysis.}
These identities concern the negative objective's local logit gradient. The parameter gradient is $(\partial z/\partial\theta)^\top g$, and the complete update combines many prefixes and both feedback branches. Finite steps and optimizer transformations therefore lie outside the local direction statement. Bounded logit gradients are also a property of normalized forward KL; the result here specifies the exact dependence on remaining event-mass error.

\subsection{Relation to conditional supervision}
\label{app:conditional-extension}
\label{app:conditional-theory}
To make the additional constraint imposed by tokenwise matching explicit, let $r=p^\star(\cdot\mid D)$, $s=q(\cdot\mid D)$ and $J_D=\KL(r\|s)$. A family of extensions is
\begin{equation}
 \ell_-^{(\lambda)}=B(P,Q)+\lambda\KL(r\|s).
 \label{eq:extended-negative-loss}
\end{equation}
CS-OPD uses $\lambda=0$. For a fixed positive $\lambda$, attaining zero requires both $Q=P$ and $s=r$. The extension thus retains the mass constraint while adding a particular allocation within the event. For singleton events, $J_D=0$ automatically; allocation supervision only adds information when the event contains multiple tokens.

\paragraph{The chain-rule weight.}
Represent each event member separately and merge all nonmembers into one complement category. The resulting distributions are $(Pr,1-P)$ and $(Qs,1-Q)$. Expanding their KL gives
\begin{equation}
\begin{split}
 &\KL\bigl((Pr,1-P)\|(Qs,1-Q)\bigr)\\
 &\qquad=B(P,Q)+PJ_D.
\end{split}
 \label{eq:coarse-kl}
\end{equation}
The coefficient $P$ follows from decomposing a normalized distribution. By contrast, $0.1J_D$ assigns the same coefficient to each active event regardless of its target mass. The two controls therefore test different strengths of within-event supervision while leaving the event reference unchanged.

Since $s$ is the softmax restricted to event logits, the conditional gradient is
\begin{equation}
 \frac{\partial J_D}{\partial z_j}
 =\begin{cases}s_j-r_j,&j\in D,\\0,&j\notin D.\end{cases}
 \label{eq:conditional-gradient}
\end{equation}
It can remain nonzero after event mass has reached $P$. This is the distinction between satisfying a collective target and reproducing its internal proportions. Although the conditional gradient has no direct complement-logit component, changing event logits can still change the full-softmax event probability.

\paragraph{Selected-support cross-entropy.}
For a normalized target $r$ on $D$, write $q_i=Qs_i$. Its cross-entropy becomes
\begin{equation}
\begin{split}
 -\sum_{i\in D}r_i\log q_i
 &=-\log Q-\sum_{i\in D}r_i\log s_i\\
 &=-\log Q+\KL(r\|s)+H(r).
\end{split}
\end{equation}
Here $H(r)$ is constant with respect to the student. Holding conditionals fixed, the mass term favors $Q\to1$. Bernoulli supervision instead uses the teacher-derived mass $Q=P$. The distinction comes from retaining both event and complement probabilities in the objective, rather than simply rescaling a selected-token cross-entropy.

\section{Calibration and Supervision Studies}
\label{app:scale-granularity-current}
The component studies address two design questions: how to set the reference scale, and how much of the resulting reference to supervise. We first compare trained variants under a common evaluation protocol. We then hold prefixes and student probabilities fixed to measure the reference's sensitivity to teacher concentration. The former measures task performance after training; the latter tests the behavior predicted by the calibration derivation.

\subsection{Matched ablations}
\label{app:fresh-calibration}
\label{app:fresh-allocation}
The calibration and allocation controls in Figure~\ref{fig:calibration-controls} and Table~\ref{tab:mechanism-fit} vary reference calibration and within-set supervision separately. These six variants use the primary teacher--student pair and the training configuration in Appendix~\ref{app:configuration}, with 67 updates. Accuracy evaluation uses all 500 MATH-500 questions with eight responses per question and the main comparison's prompt format, decoding settings and answer grader.

The six arms share raw sampled-token routing, positive feedback and the original response denominator. The calibration comparison uses mass-only supervision throughout: it changes only the rule that supplies the scale coefficient. The allocation comparison fixes local calibration and changes only the negative objective. This separates the definition of the reference from the amount of information the student is required to match.

\paragraph{Calibration controls.}
\label{app:event-shuffle}
The Uncalibrated control (CS-OPD w/o Cal) fixes $\alpha=1$. Fixed calibration uses $\alpha\approx1.14966$ throughout training: the design-weighted geometric mean of clipped coefficients over nondegenerate raw-negative initial-student training prefixes. Weights divide each response's equal weight among selected positions and renormalize over eligible positions. Shuffled calibration permutes the clipped local coefficients among negative positions in bins of complete response length, $\lfloor\log_2 L\rfloor$. CS-OPD uses the clipped coefficient computed at each position. Non-singleton bins in the shuffled control use a permutation without fixed points; singleton bins retain their coefficient. A separate random-number generator performs this permutation. Each receiving position keeps its own candidates and teacher mass. The permutation preserves the coefficient multiset within each bin, and all variants retain raw routing, positive feedback and response normalization.

The fixed control tests whether one global scale is sufficient. The shuffled control tests the importance of assigning a coefficient to its own prefix while preserving its distribution within length bins. Student scores and candidate identities remain local to each position.

\paragraph{Allocation controls.}
Let $r=p^\star(\cdot\mid D)$, $s=q(\cdot\mid D)$ and $J_D=\KL(r\|s)$. The controls add either $0.1J_D$ or $PJ_D$ to $B(P,Q)$. The latter is the KL over individual event members and one merged complement, as derived in Equation~\ref{eq:coarse-kl}. Both variants use the same calibrated target construction as CS-OPD. Comparing them with mass-only supervision tests whether requiring the teacher's conditional proportions improves the trained student under this protocol.

\subsection{Measuring mass and conditional fit}
\label{app:fit-measurement}
For the fit measurements in Table~\ref{tab:mechanism-fit}, we select one eligible raw-negative position per question from the reconstructed initial-student bank without using answer correctness. Initial teacher and student scores fix $D,P,r$ before final-checkpoint scoring. Mass fit covers 499 active events, conditional KL covers 489 multi-member events, and accuracy uses all 500 questions.

The final checkpoints score the same token identities at the same prefixes. For question $j$ with a selected event, write $Q_j=q_\theta(D_j\mid h_j)$. We report the absolute mass error and Bernoulli discrepancy as
\begin{align}
 E_{\rm mass}&=\frac{1}{499}\sum_j|P_j-Q_j|,\\
 E_{\rm Ber}&=\frac{1}{499}\sum_jB(P_j,Q_j).
\end{align}
The first measures the probability shortfall or excess directly. The second also depends on proximity to the probability boundaries: the same absolute gap can incur a different Bernoulli KL when $P_j$ or $Q_j$ is near zero or one.

Conditional fit uses only the 489 events containing at least two members:
\begin{equation}
 E_{\rm cond}=\frac{1}{489}\sum_{j:\,|D_j|>1}
 \KL\bigl(r_j\|q_\theta(\cdot\mid D_j,h_j)\bigr).
\end{equation}
Singleton events have no internal allocation to fit. Excluding them keeps this metric focused on the additional constraint introduced by conditional supervision. All KL values use natural logarithms and are reported in nats.

Using a fixed reference bank gives every checkpoint the same targets, so changes in fit reflect the student distributions. The accuracy column evaluates generated answers on the full benchmark. Table~\ref{tab:mechanism-fit} pairs these measurements to show how objective fit relates to task performance.

\subsection{Paired accuracy and truncation}

\begin{table}[t]
\centering\small
\setlength{\tabcolsep}{6pt}
\begin{tabular}{@{}lrr@{}}
\toprule
Control & $\Delta$ Avg@8 (\%) & Cap (\%) \\
\midrule
Uncalibrated & +2.95 & 8.35 \\
Fixed calibration & +1.93 & 8.70 \\
Shuffled calibration & +1.18 & 7.73 \\
CS-OPD & --- & 6.45 \\
CS-OPD $+0.1J_D$ & +0.93 & 6.85 \\
CS-OPD $+PJ_D$ & +3.40 & 9.18 \\
\bottomrule
\end{tabular}
\caption{Accuracy differences and truncation in the component study. Positive $\Delta$ favors CS-OPD. Cap is the percentage of responses reaching the 31,744-token limit.}
\label{tab:mechanism-behavior}
\label{tab:mechanism-endpoints}
\end{table}

\paragraph{Accuracy and truncation.}
Table~\ref{tab:mechanism-behavior} shows absolute accuracy gains of 2.95\% from calibration and 3.40\% over mass-weighted conditional matching. Both differences have positive paired intervals. The smaller differences from shuffled calibration and weak conditional matching are less certain. Cap rates describe truncation under the same decoder.

\paragraph{Paired question bootstrap.}
Let $\bar c_j^{\rm CS}$ and $\bar c_j^{\rm control}$ be the mean correctness of the eight responses to question $j$. The paired difference is
\begin{equation}
 \widehat\Delta=\frac{100}{500}\sum_{j=1}^{500}
 \bigl(\bar c_j^{\rm CS}-\bar c_j^{\rm control}\bigr).
\end{equation}
For each bootstrap draw, we sample 500 question indices with replacement and recompute this mean using the same indices for both methods. All eight responses remain grouped with their question. This preserves the pairing of question difficulty and avoids treating the 4,000 responses as independent questions.

Intervals use 10,000 paired question-bootstrap draws and the 2.5th and 97.5th percentiles of the resulting differences. They quantify question sampling at fixed checkpoints and are not adjusted for multiple comparisons. Methods share the decoding configuration; generated responses can differ because the model distributions differ.

The 95\% intervals for the differences in Table~\ref{tab:mechanism-behavior}, in percentage points, are $[1.78,4.15]$ against Uncalibrated, $[0.60,3.25]$ against Fixed calibration and $[-0.08,2.40]$ against Shuffled calibration. Against the allocation controls, they are $[-0.33,2.15]$ for CS-OPD $+0.1J_D$ and $[2.13,4.65]$ for CS-OPD $+PJ_D$.

\paragraph{Response length.}
Figure~\ref{fig:calibration-controls} reports mean generated response length across correct and incorrect answers. The CS-OPD mean is 2,422.4 tokens. Length and cap rate describe generation behavior. Table~\ref{tab:mechanism-behavior} reports accuracy differences and the fraction of responses ending at the length limit.

\paragraph{Additional calibration evaluations.}
An additional comparison gives 50.40\% accuracy for CS-OPD and 49.55\% for CS-OPD w/o Cal, an absolute difference of 0.85\% with interval $[-0.40\%,2.05\%]$ from 5,000 bootstrap draws. An earlier evaluation of the matched checkpoints gave $+0.80\%$ with interval $[-0.73\%,2.38\%]$ under different runtime and sampling settings. These supplementary evaluations are reported separately from the matched six-arm comparison.

\paragraph{Benchmark checks.}
MATH-500 informed method development; excluding its two exact training-prompt matches leaves 498 questions. Matches hash UTF-8 JSON with SHA-256, converting arrays and scalars to native types, sorting object keys, omitting separator spaces and retaining Unicode. Message order, roles and text (including whitespace and punctuation) are unchanged. CS-OPD retains absolute gains of 3.01\% $[1.86\%,4.19\%]$ over CS-OPD w/o Cal and 3.46\% $[2.21\%,4.75\%]$ over CS-OPD $+PJ_D$.

\subsection{Sensitivity to teacher concentration}
\label{app:event-mechanism}
The diagnostics use two preselected initial-student responses per MATH-500 question, with up to 16 positions sampled within the first 8,192 tokens without correctness selection. Reconstructed prefixes yield 14,486 positions from 998 responses; 5,626 positions from 997 responses satisfy the raw-negative route. Each question receives equal weight, divided among its eligible responses and positions.

For a diagnostic $f_{jrt}$ at position $t$ of eligible response $r$ to question $j$, the aggregation is
\begin{equation}
 \langle f\rangle=\frac{1}{N_q}\sum_j
 \frac{1}{|\mathcal R_j|}\sum_{r\in\mathcal R_j}
 \frac{1}{|\mathcal T_{jr}|}\sum_{t\in\mathcal T_{jr}}f_{jrt}.
 \label{eq:diagnostic-weighting}
\end{equation}
Here $\mathcal R_j$ contains responses with eligible positions, and $\mathcal T_{jr}$ contains those positions. This gives equal influence to questions despite variation in response length and the number of negative positions. In the concentration comparison, $N_q=500$.

\begin{figure*}[t]
  \centering
  \includegraphics[width=\textwidth]{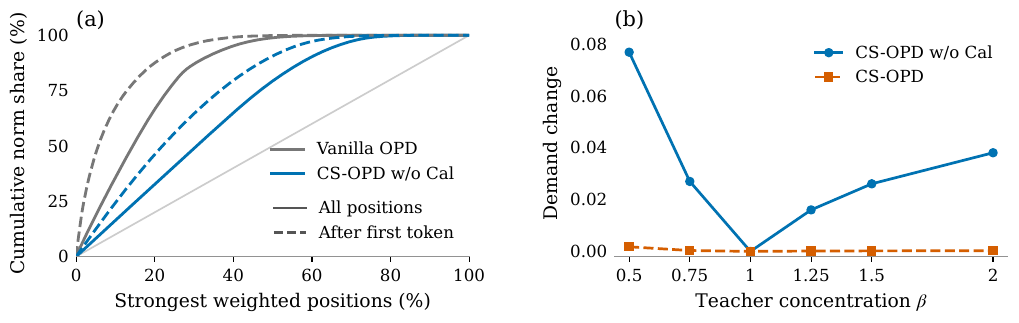}
  \caption{Negative-branch diagnostics on common initial-student prefixes.
  (a) Cumulative local-logit $L_1$ norm share over weighted positions ranked per objective.
  Solid/dashed curves include/exclude the first response token; the diagonal denotes uniform norms.
  (b) Deficit-demand change $|R_\beta-R_1|$, with $R_\beta=P_\beta-q_0(D_\beta)$,
  under teacher concentration $\beta$ at fixed candidates, candidate mass, student and raw routing.
  Calibration reduces scale sensitivity. Protocol: Appendix~\ref{app:scale-granularity-current}.}
  \label{fig:negative-motivation}
\end{figure*}

For the complementary signal-concentration analysis in Figure~\ref{fig:negative-motivation}(a), the local logit-gradient norms before clipping and response averaging are
\begin{align*}
G_{\rm sample}&=2|\log p_T(y)-\log q_0(y)|(1-q_0(y)),\\
G_{\rm mass}&=2(P-q_0(D))\leq2.
\end{align*}
The mass objective here uses the raw teacher reference. Each curve sorts positions by its own norm and normalizes by its total, retaining zero-norm positions and fractional boundary weights. A companion analysis excluding first-token negatives contains 4,642 positions from 477 questions; weights are recomputed for this subset. The curves summarize the concentration of local logit-gradient magnitude across the selected positions.

To isolate reference scale, we perturb teacher probabilities as $p_i^{(\beta)}=M_Cp_i^\beta/\sum_{j\in C}p_j^\beta$ for $\beta\in\{0.5,0.75,1,1.25,1.5,2\}$. Candidate identities, total candidate mass, the student and raw routing stay fixed. Each objective is compared with its own $\beta=1$ reference. Figure~\ref{fig:concentration-current} measures changes in remaining demand, $R_\beta=P_\beta-q_0(D_\beta)$, and in the negative logit gradient. Absolute differences are computed per position before response and question averaging. Calibration reduces gradient sensitivity by 97.95\%--99.20\% across the nontrivial perturbations. The evaluation includes FP32 arithmetic, coefficient clipping and fallback, which account for departures from the exact invariance conditions.

\paragraph{Demand and gradient sensitivity.}
The two panels summarize distinct quantities:
\begin{align}
 S_R(\beta)&=\left\langle|R_\beta-R_1|\right\rangle,\\
 S_g(\beta)&=\left\langle\|g^-_\beta-g^-_1\|_1\right\rangle.
\end{align}
Demand sensitivity measures how much corrective probability the reference requests. Gradient sensitivity additionally reflects which tokens belong to the event and how its correction is distributed across logits. Both are zero at $\beta=1$ by definition. Taking absolute differences before averaging prevents opposite changes at different positions from cancelling.

For each nontrivial $\beta$, the percentage reduction in gradient sensitivity is $100(1-S_g^{\rm cal}/S_g^{\rm raw})$. Each numerator and denominator compares an objective with its own unperturbed reference, quantifying resistance to the same concentration perturbation. The strong reduction agrees with the cancellation in Equation~\ref{eq:concentration-cancellation}, with residual sensitivity arising from clipping, fallback and numerical precision.

\subsection{Frozen-checkpoint negative-signal probes}
\label{app:negative-signal}
\begin{table*}[t]
\centering
\small
\setlength{\tabcolsep}{4pt}
\begin{tabular}{@{}lrrrrr@{}}
\toprule
Method & \shortstack{AMC2023\\Avg@8} & \shortstack{MATH-500\\Avg@8} & \shortstack{MinervaMath\\Avg@8} & \shortstack{AIME2024\\Avg@32} & Average \\
\midrule
\multicolumn{6}{@{}l@{}}{\textbf{Qwen3-4B-Instruct-2507 $\rightarrow$ Qwen3-1.7B-Base}} \\
\midrule
Initial student & 16.88 & 24.30 & 6.34 & 1.77 & 12.32 \\
Vanilla OPD & 23.75 & 42.53 & 11.63 & 3.33 & 20.31 \\
CS-OPD & \textbf{29.69} & \textbf{51.90} & \textbf{14.15} & \textbf{4.79} & \textbf{25.13} \\
\midrule
\multicolumn{6}{@{}l@{}}{\textbf{Qwen3-4B $\rightarrow$ Qwen3-0.6B-Base}} \\
\midrule
Initial student & 5.63 & 6.30 & 2.99 & 0.52 & 3.86 \\
Vanilla OPD & 5.31 & 8.18 & 3.13 & 0.31 & 4.23 \\
CS-OPD & \textbf{21.25} & \textbf{41.60} & \textbf{8.73} & \textbf{1.77} & \textbf{18.34} \\
\midrule
\multicolumn{6}{@{}l@{}}{\textbf{Qwen3-4B $\rightarrow$ Qwen3-0.6B (Instruct)}} \\
\midrule
Initial student & 27.50 & 48.53 & 10.52 & 2.08 & 22.16 \\
Vanilla OPD & \textbf{28.44} & 52.58 & 10.43 & 2.60 & 23.51 \\
CS-OPD & \textbf{28.44} & \textbf{53.53} & \textbf{11.58} & \textbf{3.67} & \textbf{24.30} \\
\midrule
\multicolumn{6}{@{}l@{}}{\textbf{JustRL-DeepSeek-1.5B $\rightarrow$ DeepSeek-R1-Distill-Qwen-1.5B}} \\
\midrule
Initial student & 69.38 & 84.05 & 28.22 & 30.52 & 53.04 \\
Vanilla OPD & 69.69 & \textbf{84.38} & 27.85 & \textbf{32.50} & 53.60 \\
CS-OPD & \textbf{73.44} & 84.13 & \textbf{28.49} & 29.90 & \textbf{53.99} \\
\bottomrule
\end{tabular}
\caption{Additional teacher--student comparisons. Base entries reproduce Table~\ref{tab:main}. Bold marks the best score within each pair, including ties.}
\label{tab:additional-pairs}
\end{table*}

\paragraph{Probe protocol.}
We use the initial Qwen3-1.7B-Base student and Qwen3-4B-Instruct-2507 teacher.
We randomly permute training questions with integer reference answers and
non-thinking prompts of at most 1,024 tokens. After reserving 64 development
questions, we fix 512 probe questions and 256 signal questions with distinct
message sequences, without model-score or outcome filtering. Signal questions
and probes are disjoint. The shared diagnostic bank was also used in an earlier
fixed-checkpoint analysis. One response per signal is capped at
4,096 tokens, with at most 16 selected positions. The bank contains 3,667
positions, of which 1,560 receive negative feedback.
Probes measure token-mean NLL of supplied numeric answers from the same source,
with gradients averaged across questions. The estimates characterize local
likelihood transfer at the initial checkpoint.

Negative-objective gradients retain the same selected-position denominator,
including zero-contribution positions. Clipped Vanilla caps the negative
coefficient magnitude at one. Gradient cosines use full-model parameter gradients.
Teacher and rollout inference use BF16; student scoring and parameter probes
use FP32 with TF32 disabled. Saved full-vocabulary scores are renormalized in
FP64 before routing and targets are frozen. This resolves one rounded
teacher--student tie as a negative residual of approximately $-5.6\times10^{-8}$.
Cosines exclude zero gradients, while positive-alignment fractions count them
as nonpositive. All four methods have nonzero gradients on all 256 signal questions.

All 256 signal questions in the fixed bank order are split consecutively into
16 groups of 16, shared across methods. Each group defines a mean gradient $g$.
Each perturbation independently starts from the same checkpoint and sets
$\theta'=\theta-s\lVert\theta\rVert_2g/\lVert g\rVert_2$,
with $s\in\{10^{-6},3\cdot10^{-6},10^{-5},3\cdot10^{-5}\}$.
Parameter restoration is checked bitwise; answer NLL on two probes agrees
within $10^{-4}$ nats/token after restoration, allowing batched-scoring rounding.
Point estimates average changes over the 16 groups and 512 probes.
Each of 10,000 bootstrap replicates independently resamples groups and probes
with replacement; paired contrasts reuse these indices across methods.
Intervals condition on the checkpoint and reflect variation across signal groups
and probe questions. The symmetric-log linear
regions are $\pm0.015$ for NLL reduction and $\pm0.003$ for answer-margin change.

\begin{figure}[t]
\centering
\includegraphics[width=\columnwidth]{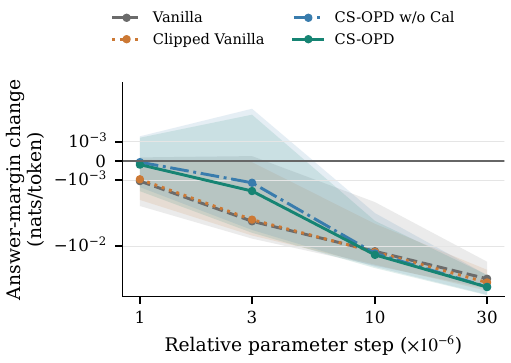}
\caption{Correct--wrong numeric-answer margin under the same parameter perturbations.
Positive change would indicate better discrimination. Bands use the same
signal-group and probe-question bootstrap as Figure~\ref{fig:negative-signal}b;
the vertical scale is symmetric logarithmic.}
\label{fig:negative-margin}
\end{figure}

\paragraph{Answer discrimination.}
The companion check compares correct-answer log likelihood with a deterministic
wrong numeric answer. For gold integer $v$, we take the first $v+\delta$ from
ordered offsets $+1,-1,+2,-2$ preserving decimal-string length, and require
equal student-tokenizer counts. Both answers use the same scoring prefix.
Figure~\ref{fig:negative-margin} reports all margin changes; positive values
would indicate improved discrimination under this particular numeric distractor.

\paragraph{Earlier sample bank.}
An earlier diagnostic used 1,024 signal questions and 256 disjoint probes,
with its parameter-perturbation comparison restricted to 256 signals. Positive-alignment
fractions were 53.22\%, 52.54\%, 95.21\%, and 95.51\% for Vanilla, Clipped
Vanilla, CS-OPD w/o Cal, and CS-OPD, respectively. Its largest-step mean
NLL gain was negative for Vanilla and Clipped Vanilla. Both banks show
substantially higher positive alignment for the two mass objectives. The current
bank extends the likelihood evaluation to 512 probes while using the same 256
signals for gradient alignment and parameter perturbations.

\paragraph{Companion concentration protocol.}
The companion concentration analysis holds candidate identities, teacher candidate
mass, student and raw routing fixed. It recomputes deficit membership and target
mass after each transformation; CS-OPD also re-estimates calibration.
Absolute deficit-demand changes are averaged within questions, then across eligible
questions, including clipping, fallback and numerical exceptions.
At $\beta=0.5$, 14.20\% of question-balanced calibrated coefficients are clipped.

\section{Additional Results}
\label{app:additional-pairs}
\label{app:deepseek-results}

\subsection{Student initializations}
Table~\ref{tab:additional-pairs} summarizes the initial student, Vanilla OPD and CS-OPD across four teacher--student pairs. It repeats the two Base settings from Table~\ref{tab:main} and adds instruction-tuned and reasoning-distilled students. The AOPD (adapted) comparisons for Base students are reported in the main table.

For the instruction-tuned 0.6B student, CS-OPD reaches 24.30\% Average versus Vanilla's 23.51\%. For the reasoning-distilled student, the corresponding values are 53.99\% and 53.60\%. Both additional initializations yield positive average gains, extending the main comparison to instruction-tuned and reasoning-distilled students.

The Base blocks reproduce the main results. The reasoning-distilled pair uses step 67 for Avg@8 and a separate checkpoint evaluation for AIME2024 Avg@32.

\subsection{Training-dynamics protocol}
\label{app:minerva-trajectory}
Figure~\ref{fig:training-dynamics} examines the first 90 updates of 134-step training trajectories. This window is separate from the 67-step main comparison. Vanilla OPD resumes from a full-state step-15 checkpoint with a restarted rollout generator; CS-OPD and CS-OPD w/o Cal start fresh. Accuracy is measured at steps 15, 30, 45, 60, 75 and 90. Lines connect checkpoint point estimates without smoothing or an imputed step-0 value.

Each checkpoint uses 272 MinervaMath questions with four responses per question, temperature 0.7, top-$p$ 0.95, disabled top-$k$, a 31,744-token response cap, a 32,768-token context limit and stop IDs 151643/151645. All panels follow the same method-specific trajectories over the displayed window.

Accuracy uses 1,088 responses per checkpoint. Training logs report gradient norm before clipping and cap rate at the 8,192-token training limit.

\subsection{Training-signal summaries}
\label{app:training-signals}

\paragraph{Measurement protocol.}
Table~\ref{tab:training-signals} and the training-reference and coverage summaries use steps 1--67: the 1.7B runs are the trajectories underlying Figure~\ref{fig:training-dynamics}, and the 0.6B runs are the completed Vanilla and CS-OPD trajectories. Each summary describes one recorded trajectory per method and pair; Table~\ref{tab:main} reports the multi-run task-accuracy averages. Both pairs use batches of 264 responses, an 8,192-token cap and ten warm-up updates. Gradient norms are recorded before clipping, and response capping is classified by generated length.

\paragraph{Relative norm fluctuations.}
Let $g_t>0$ be the logged pre-clipping parameter-gradient $L_2$ norm. We compute
\begin{equation}
 J_g=\underset{t=11,\ldots,66}{\operatorname{median}}
 \left|\log g_{t+1}-\log g_t\right|.
\end{equation}
The 56 adjacent-step differences cover steps 11--67, excluding warm-up and its boundary. Using this same window for all three 1.7B methods gives $J_g=0.251$, $0.096$ and $0.121$ for Vanilla, Uncalibrated and CS-OPD, respectively, matching Section~\ref{sec:training-traces}. Multiplication of every $g_t$ by a fixed positive constant leaves $J_g$ unchanged, making it a scale-invariant summary of relative norm fluctuations.

\paragraph{Token share of capped trajectories.}
For batch size $n_t$, capped-response fraction $c_t$, mean response length $\bar L_t$ and cap $L_{\max}$, we compute
\begin{equation}
 W_{\rm cap}=\frac{\sum_{t=1}^{67}n_tc_tL_{\max}}
 {\sum_{t=1}^{67}n_t\bar L_t}.
\end{equation}
The table reports $100W_{\rm cap}$ by pooling token totals across steps. All included batches have zero aborted responses and logged maximum length equal to the configured cap. The statistic quantifies how much generated text belongs to responses that reach this limit.

\paragraph{Coverage and reference changes.}
At each step, negative-route frequency divides routed-negative positions by valid response positions; effective coverage divides positions with a nonempty negative event by routed-negative positions. Mean set size divides the selected candidate count by the nonempty negative-event count. We average these ratios equally across the 67 steps. Scale coefficients and raw--calibrated Jaccard overlap are averaged within responses over all valid positions, then across responses and steps. For empty unions, Jaccard is one. Thus, overlap covers the full valid-token population, including reference comparisons at positive-feedback positions; effective coverage conditions on negative feedback.

Calibration clips the coefficient at 0.281\% and 0.299\% of valid positions for 1.7B and 0.6B, respectively, using step-averaged count ratios. Both traces record zero scale fallbacks and zero raw-route changes. The maximum candidate-mass preservation error across either trace is below $9\times10^{-7}$. Within that preserved total, calibration redistributes probability and changes the deficit event's membership and requested mass. These checks confirm that reference adaptation operates throughout the recorded trajectories with accurate mass preservation.

\section{Additional Related Work}
\label{app:related-work}

\paragraph{Distillation objectives and student-generated data.}
Knowledge distillation transfers soft teacher predictions~\citep{kd}, while sequence-level distillation trains on teacher-generated outputs~\citep{seqkd}. MiniLLM uses reverse KL for generative language-model distillation~\citep{minillm}; GKD studies alternative divergences with on-policy and off-policy data~\citep{gkd}. DistiLLM combines skew KL objectives with adaptive reuse of student-generated outputs~\citep{distillm}. These works distinguish the choice of divergence from the source of training trajectories. CS-OPD retains student-generated trajectories and changes the corrective constraint at negative-feedback positions.

\paragraph{Refining the on-policy teacher signal.}
Sampled OPD uses teacher--student log ratios as dense token feedback~\citep{tmlopd}. ExOPD generalizes this formulation through reward extrapolation~\citep{exopd}. \citet{reopold} introduce REOPOLD (Relaxed On-Policy Distillation), using mixture-based reward clipping and entropy-based token sampling. \citet{stableopd} propose Veto, which constructs a geometric target distribution in logit space. Entropy-aware OPD adds forward-KL guidance when teacher entropy is high~\citep{entropyopd}, and vOPD introduces a control-variate baseline to reduce estimator variance~\citep{vopd}. CS-OPD instead specifies the collective probability assigned to calibrated deficit tokens.

\paragraph{Compatibility, initialization and supervision selection.}
\citet{rethinkingopd} study teacher--student thinking-pattern compatibility and knowledge novelty, while Simple-OPD examines teacher-compatible warm-up~\citep{simpleopd}. Our main comparison trains directly from Base weights. KAT filters persistent low-KL rollout suffixes~\citep{kat}, and AOPD applies teacher-head divergence guidance in non-positive advantage regions~\citep{aopd}. CS-OPD specifies the amount of collective correction within a selected set, leaving its conditional allocation unconstrained by the negative objective.

\paragraph{Scale and supervision granularity.}
Logit standardization separates score relations from magnitude in distillation~\citep{logitstandardization}; CS-OPD adapts local spread while preserving candidate mass. Decoupled knowledge distillation separates target-class and non-target-class terms~\citep{dkd}. Our event instead comprises multiple deficit tokens and changes with the student. Label relaxation replaces a single probability target with a set of admissible distributions~\citep{labelrelaxation}, providing a related perspective on partial supervision. Here, the constraint $q(D)=P$ admits arbitrary conditionals within the event and its complement, with the information-projection interpretation in Appendix~\ref{app:projection-proof}.

\end{document}